\documentclass[letterpaper]{article} % DO NOT CHANGE THIS
\usepackage{aaai2027}  % DO NOT CHANGE THIS
\usepackage[hyphens]{url}  % DO NOT CHANGE THIS
\usepackage{graphicx} % DO NOT CHANGE THIS
\usepackage{natbib}  % DO NOT CHANGE THIS AND DO NOT ADD ANY OPTIONS TO IT
\usepackage{caption} % DO NOT CHANGE THIS AND DO NOT ADD ANY OPTIONS TO IT
\usepackage{amsmath}
\usepackage{amsfonts}
\usepackage{booktabs}

\newcommand{\benchmark}{\textsc{\textbf{GenMarketBench}}}
\title{GenMarketBench: A Leakage-Safe Benchmark for Evaluating\\ Generative Market Models Under Unseen Crises}
\author{Shin-Sheng Chiou\corresponding, Kei Hin Li}
\affiliations{School of Digital Economics and Management, Nanjing University\\shinsheng\_chiou@smail.nju.edu.cn}

\begin{document}

\maketitle

\begin{abstract}
Two market generators can have similar errors on their median forecasts yet assign very different probabilities to a crash. We introduce \benchmark{}, a benchmark that evaluates conditional return paths under a common calendar split. It measures interval coverage, path quality, stylized facts, and crisis recovery on 3,015 US equities over 2000--2026, with train-only scaling. The 2008 crisis is masked during training, while 2020 and 2022 are forward tests. Equity-trained checkpoints transfer to ETFs and cryptocurrencies. A separate stress test refits models on 2,007 stocks drawn from a 25,306-stock CRSP universe that includes delisted firms. Across five models, mean absolute error differs by at most 1.4\% (0.13\% among diffusions), yet absolute 80\% coverage error ranges from 1.7 to 80.0 percentage points. At full equity scale, pooled excess kurtosis approaches $1.8\times10^5$ across models, while empirical 80\% coverage still distinguishes Student-$t$ from Gaussian forward noise (0.747 vs.\ 0.722). In the CRSP bankruptcy-labeled group, their 1\% terminal value-at-risk breach rates are 4.14\% and 5.06\%, respectively. Both exceed the nominal rate.
\end{abstract}

\begin{links}
    \link{Code}{https://github.com/ianchiou28/GenMarketBench}
    \link{Dataset}{https://huggingface.co/datasets/Ianchiou/GenMarketBench-Synthetic}
\end{links}

\section{Introduction}
\label{sec:intro}

A risk manager using simulated returns needs to know how often losses exceed a model's 1\% risk threshold and how deep a drawdown its paths allow. Two models can agree on the median return every day and disagree on both quantities. Classical work on anticipated prices and market efficiency explains why predicting the direction of a price change can be difficult~\citep{samuelson1965proof,fama1970efficient}. Even a precise estimate of the conditional median leaves the width, tails, and temporal dependence of the predictive distribution undetermined.

Probabilistic forecasting already measures several of these properties. DeepAR reports quantile risk and point errors~\citep{salinas2020deepar}, TFT compares median and 90th-percentile quantile losses~\citep{lim2021tft}, and TimeGrad and CSDI report continuous ranked probability scores (CRPS)~\citep{rasul2021timegrad,tashiro2021csdi}. NsDiff evaluates both interval calibration and CRPS~\citep{ye2025nsdiff}. Financial generators are also tested against heavy tails and volatility clustering~\citep{mandelbrot1963variation,cont2001empirical,kwon2024gans}, and some combine distributional checks with VaR backtests~\citep{ericson2024deepgen}. Matching stylized facts can still leave discrepancies in trading backtests~\citep{zhang2026beyond}. For crisis evaluation, the composition of the test panel matters too. Selecting only surviving firms can bias performance estimates~\citep{brown1992survivorship}, and missing returns on adverse delistings can understate stock losses~\citep{shumway1997delisting}.

We introduce \benchmark{} to test how model rankings change when point error, coverage, and realized crisis paths are measured on the same forecast windows. We call this evaluation \textit{accuracy-neutral} (ANON) because it reports point error and distributional scores separately. For \textit{crisis inpainting}, a model sees the pre-crisis history and samples $N$ continuations. We compare them with realized crash depth, drawdown, rebound, and interval coverage. All 3,015 US equities share calendar splits and training-only scalers. The 2008 carve-out tests retrospective reconstruction, while 2020 and 2022 test future crises. Equity checkpoints are applied unchanged to ETFs and cryptocurrencies. A separate CRSP experiment refits both diffusion variants on a panel including delisted stocks. Within one reference model, substituting Student-$t$ ($\nu{=}5$) for Gaussian forward noise gives a controlled comparison of the two noise laws.

Three comparisons illustrate what these measures capture. Removing the stochastic generator slightly lowers MAE but collapses interval coverage to zero and increases the volatility-clustering gap from at most 0.04 to 0.331. In the 160-equity panel, Student-$t$ noise reduces the excess-kurtosis gap from 11.04 to 4.24. At the full 3,015-equity scale, outliers push pooled kurtosis to about $1.8\times10^5$ across models, while empirical 80\% coverage remains closer to nominal for Student-$t$ (0.747) than Gaussian noise (0.722). Finally, Student-$t$ lowers the mean 1\% terminal VaR breach rate in each of the four reported CRSP groups. The relative decrease is 16.8\% for survivors and 18.2\% for bankruptcy-labeled firms, with both variants still exceeding nominal risk. Our key contributions are summarized as follows:
\begin{itemize}
  \item We introduce \benchmark{}, a leakage-safe crisis-inpainting benchmark scoring calibration, path quality, stylized facts, crisis recovery, zero-shot cross-asset transfer, and a CRSP panel including delisted stocks, with released protocol and evaluation code.
  \item We formulate an accuracy-neutral criterion (ANON) centered on calibrated conditional distributions and demonstrate dissociation from point error, where the lowest-MAE model has zero interval coverage and the largest stylized-fact gaps among the neural models.
  \item We show that interval calibration maintains consistent model rankings from a curated 160-name panel to the full 3,015-name universe and across unseen crises and assets, where moment-based tail metrics degenerate.
  \item We distinguish tail losses in the 25,306-stock CRSP source universe from out-of-sample risk forecasts in the 2,007-stock modeling panel and report breach rates by listing status.
\end{itemize}

\section{Related Work}
\label{sec:related}

\paragraph{Diffusion Models for Time Series.}
Early diffusion models learned to reverse a gradual noising process~\citep{sohldickstein2015nonequilibrium}. DDPMs developed a discrete denoising formulation~\citep{ho2020ddpm}, and score-based stochastic differential equations subsequently provided a common continuous-time framework~\citep{song2021scorebased}. TimeGrad~\citep{rasul2021timegrad} generates observations one step at a time, while CSDI~\citep{tashiro2021csdi} treats forecasting as conditional imputation. TSDiff guides an unconditional trajectory model with the observed prefix~\citep{kollovieh2023tsdiff}. NsDiff accounts for nonstationary location and scale~\citep{ye2025nsdiff}. These architectures offer different ways to construct the conditional distribution that our protocol evaluates.

\paragraph{Heavy-Tailed Diffusion Processes.}
Student-$t$ diffusion derives a conditional Student-$t$ denoising posterior~\citep{pandey2025heavytailed}, and denoising L\'evy probabilistic models use an $\alpha$-stable perturbation~\citep{shariatian2025dlpm}. Non-Gaussian score matching also covers geometric Brownian and square-root diffusions~\citep{tang2026tweedie}. In financial generation, \citet{kim2025gbm} use geometric Brownian motion for forward noising. \citet{wang2025levy} model asset dynamics with a neural jump diffusion for density and risk forecasting. Diffolio uses hierarchical attention and a correlation regularizer for portfolio forecasts~\citep{cho2026diffolio}, while \citet{huk2026copula} fit heavy-tailed marginals and model dependence with a diffusion copula. Our paired experiment changes the forward noise law in a common denoiser to measure its effect on the sampled paths.

\paragraph{Evaluation of Generative Financial Models.}
Financial time-series studies test whether generators reproduce empirical return distributions and serial dependence~\citep{ericson2024deepgen,kwon2024gans}. Classical GARCH models track conditional variance and can use Student-$t$ innovations~\citep{bollerslev1986garch,bollerslev1987speculative}. Other approaches model regime-conditional return distributions with heavy-tailed hidden Markov models~\citep{alswaidan2026hmm} or model transaction flows at the microstructure level~\citep{kawawa2026tradefm}. We score marginal forecasts with CRPS~\citep{matheson1976scoring,gneiting2007proper}. The probability integral transform (PIT) provides a complementary calibration diagnostic~\citep{gneiting2007calibration}. Energy and variogram scores evaluate joint forecasts~\citep{gneiting2008multivariate,scheuerer2015variogram}. VaR backtests distinguish the frequency of breaches from their temporal independence~\citep{kupiec1995techniques,christoffersen1998interval}.

\paragraph{Benchmark Gap.}
In \benchmark{}, a shared calendar and training-only scaling fix the data available to each model. We score marginal and joint paths, test transfer to held-out crises and assets, and separately fit a panel that includes delisted firms. Applying the same scoring rules and sample budget within each comparison lets us ask whether model rankings survive changes in market conditions and panel composition.

\begin{figure*}[t]
\centering
\includegraphics[width=\textwidth]{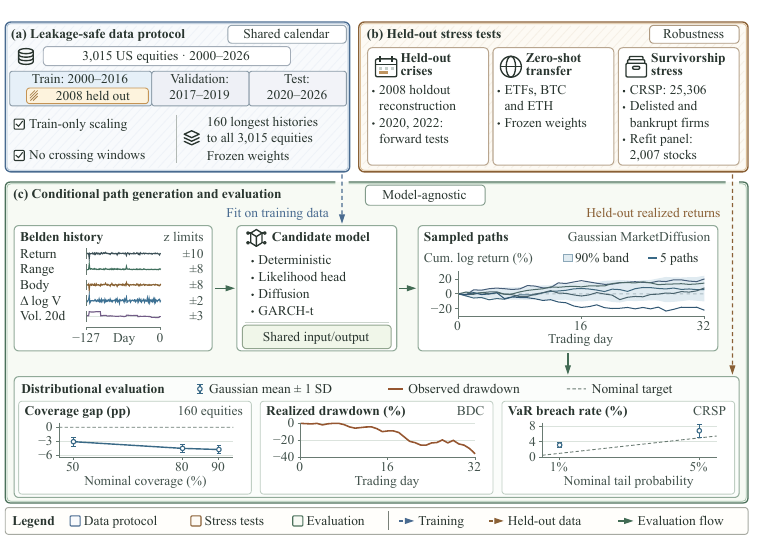}
\caption{\benchmark{} scores distributions alongside point error. The October 2007--June 2009 holdout is retrospective because training includes later years. For Belden Inc. (BDC), the 128-day history ends on 27 January 2020. Feature axes use training $z$-scores. Five of 150 paths are shown with the pointwise 90\% band from all 150. Coverage gap is empirical minus nominal coverage in percentage points. Drawdown uses the realized within-window peak. We score 32-day value-at-risk (VaR) on compounded daily simple returns from the Center for Research in Security Prices (CRSP). Bars summarize seeds 7, 17, and 27. The coverage inset uses their population SD as in Figure~\ref{fig:calib}. The CRSP inset uses their sample SD as in Figure~\ref{fig:surv}. Dashed lines mark zero gap and nominal breach rates.}
\label{fig:workflow}
\end{figure*}

\section{Preliminary}
\label{sec:prelim}

\paragraph{Problem Setup.}
For a single asset on trading day $t$, let $r_t \in \mathbb{R}$ denote the daily log return and $\mathbf{f}_t \in \mathbb{R}^d$ ($d{=}5$) the OHLCV-derived feature vector (log return, intraday range, candle body, log-volume change, and rolling volatility). Given the preceding $L{=}128$ trading days $\mathbf{f}_{t-L+1:t}$, the primary equity task is to model the conditional distribution of the next $H{=}32$ daily log returns, $p(r_{t+1:t+H} \mid \mathbf{f}_{t-L+1:t})$. Each model outputs $N$ sampled trajectories; all distributional metrics operate on those samples rather than point estimates.

\paragraph{Denoising Diffusion Models.}
Let $x_0 = r_{t+1:t+H} \in \mathbb{R}^H$ be a clean return trajectory. A DDPM~\citep{ho2020ddpm} corrupts $x_0$ over steps $k \in \{1,\dots,T\}$ ($T{=}100$ in our reported checkpoints):
\begin{equation}
x_k = \sqrt{\bar\alpha_k}\,x_0 + \sqrt{1-\bar\alpha_k}\,\epsilon,
\label{eq:forward}
\end{equation}
where $\bar\alpha_k$ is a decreasing variance schedule and $\epsilon \in \mathbb{R}^H$ is injected noise. A denoiser $\epsilon_\theta(x_k, k, c)$ predicts $\epsilon$ given $x_k$, step $k$, and context encoding $c$ of $\mathbf{f}_{t-L+1:t}$; generation reverses the chain from prior noise $x_T$. Standard DDPMs use Gaussian $\epsilon$. Our sole controlled modification replaces it with unit-variance Student-$t(\nu)$ noise, recovering Gaussian as $\nu \to \infty$.

\paragraph{Evaluation Measures.}
\textit{Calibration} (coverage) at nominal level $\gamma \in (0,1)$ is the fraction of realized returns inside the central-$\gamma$ sample band; an ideal model matches $\gamma$. \textit{CRPS} jointly scores marginal sharpness and calibration~\citep{matheson1976scoring,gneiting2007proper}. \textit{Value-at-Risk} (VaR) and \textit{Expected Shortfall} (ES) at 1\% summarize left-tail losses. \textit{Stylized-fact distances} are absolute gaps $|s(\text{gen}) - s(\text{real})|$ for excess kurtosis, volatility clustering, leverage, and return autocorrelation.

\section{Benchmark Design}
\label{sec:benchmark}

As shown in Figure~\ref{fig:workflow}, \benchmark{} is a fixed evaluation pipeline in which any candidate model enters as a black box mapping $\mathbf{f}_{t-L+1:t}$ to $N$ sampled return trajectories.

\subsection{Benchmark Construction}
\label{sec:construction}

\paragraph{Data and Universe.}
The primary universe comprises 3,015 US equities with at least eight years of history over 2000--2026 under one manifest. From split- and dividend-adjusted daily OHLCV bars we compute five features (log return, intraday range, candle body, log-volume change, and 20-day volatility). Dates are parsed and sorted, unparseable rows dropped, missing trading days never forward-filled, and NaNs from differencing or rolling windows zero-filled after construction; a sanity flag marks extreme ($|r_t| > 0.5$) days. Primary distribution and stylized-fact tables use the 160 longest-history equities for tractability, while identical checkpoints are re-run on all 3,015 names without retraining.

\paragraph{Leakage-Safe Protocol.}
Three rules prevent look-ahead leakage. First, a global calendar split applies to every asset: train before 2017, validate 2017--2019, and test from 2020 onward, discarding straddling windows. Second, all scalers are fitted strictly on training data. Third, the 2008 crisis (2007-10 to 2009-06) is carved out of training as a held-out interior episode, while 2020 and 2022 fall naturally in test. Because training still includes post-2009 data, 2008 is a temporally masked reconstruction rather than a point-in-time forecast; 2020 and 2022 are genuine future tests.

\paragraph{Stress and Transfer Panels.}
The CRSP daily stock file spans 25,306 US common stocks from 2000 to 2025. In the source universe, 57.7\% were delisted and 4,318 carry a failure or bankruptcy label. We use this universe for descriptive daily tails. The fitted CRSP panel contains 2,007 stocks after eligibility screening and identifier-based subsampling. It uses daily simple returns. Eligibility includes the last valid exchange and a full-history median-price screen. The resulting panel supports a retrospective comparison of listing-status groups. Eight source records coded as exactly $-100\%$ fell outside the eligible set, so the modeling panel contains no realized day with that value. For cross-asset transfer, equity-trained checkpoints run unchanged on index and sector ETFs and on BTC and ETH.

\subsection{Evaluation Protocol and Instrument}
\label{sec:protocol}

\paragraph{Crisis Inpainting and Scoring Families.}
Following Figure~\ref{fig:workflow}, ensembles are scored across four families: \textbf{(A)~Calibration and Path Quality} (CRPS, 50/80/90\% coverage, multivariate energy and variogram scores); \textbf{(B)~Crisis Inpainting}, conditioning on the $L$-day pre-crisis history of an unseen crash to score $q_{05}$ crash-depth hit-rate, drawdown, rebound, and interval coverage; \textbf{(C)~Tail Fidelity} (1\% terminal VaR breach, ES, and stylized-fact distances); and \textbf{(D)~Robust Transfer} (full 3,015-name evaluation, CRSP retraining, and zero-shot ETF/crypto tests). Because a 1\% tail holds only 0.5 expected samples per window at $N{=}50$, those 1\% VaR columns serve as exploratory relative diagnostics rather than resolved quantiles.

\paragraph{Reference Diffusion Instrument.}
MarketDiffusion (MD) encodes the preceding $L$ days with a Transformer and samples $H$ daily returns with a cross-attention denoiser. We keep the variance schedule in Eq.~\eqref{eq:forward} and set $\nu=5$ for the Student-$t$ variant. Each standardized noise coordinate is $z\sqrt{(\nu-2)/u}$, with independent $z\sim\mathcal{N}(0,1)$ and $u\sim\chi^2_\nu$. The sampler retains the Gaussian DDPM reverse coefficients. Exact heavy-tailed constructions use their own reverse laws~\citep{pandey2025heavytailed,shariatian2025dlpm}. A subsequent training-only GARCH-$t$ check excluded the 2008 carve-out and fit the two remaining history segments separately for each of 160 assets. The median of the asset-level estimates was 4.85 (interquartile range 4.08--6.10), placing the experimental setting near the center of this panel.

\section{Experiments}
\label{sec:experiments}

\subsection{Experimental Setup}
\label{sec:setup}

\paragraph{Baselines.}
Each baseline isolates one modeling factor under shared splits and scalers. The within-model control, MD~(Gaussian), differs from MD~(Student-$t$) solely in its Gaussian forward noise. A deterministic Transformer with the same encoder outputs point forecasts to ablate the generator. A per-step Student-$t$ likelihood head trained by negative log-likelihood (NLL) keeps marginal tails while removing iterative diffusion. External diffusion baselines include TimeGrad~\citep{rasul2021timegrad}, CSDI~\citep{tashiro2021csdi}, a TSDiff-style unconditional inpainting model~\citep{kollovieh2023tsdiff}, and an NsDiff-style location-scale residual diffusion model~\citep{ye2025nsdiff}. A per-asset GARCH(1,1)-$t$~\citep{bollerslev1986garch,bollerslev1987speculative} refitted at each forecast origin using up to 1,200 preceding daily returns serves as the classical econometric baseline.

\paragraph{Protocol and Environment.}
We train neural models with seeds 7, 17, and 27. The panels cover 160 and 3,015 equities, zero-shot ETF and cryptocurrency transfer, and CRSP. On CRSP we retrain Gaussian and Student-$t$ MD. Sample budgets are matched per comparison: $N{=}50$ for distributional and transfer tables, $N{=}48$ for crisis head-to-head comparisons, and $N{=}200$ for GARCH-$t$ and CRSP tail checks. Single-factor probes vary capacity (1.5M--11.6M parameters), backbone (CSDI/TimeGrad), tail index $\nu$, and reverse-step noise placement. Experiments ran on a single NVIDIA GeForce RTX~5060~Ti (16\,GB) GPU; the linked code provides the preprocessing, model implementations, and evaluation routines.

\begin{figure}[t]
\centering
\includegraphics[width=\columnwidth]{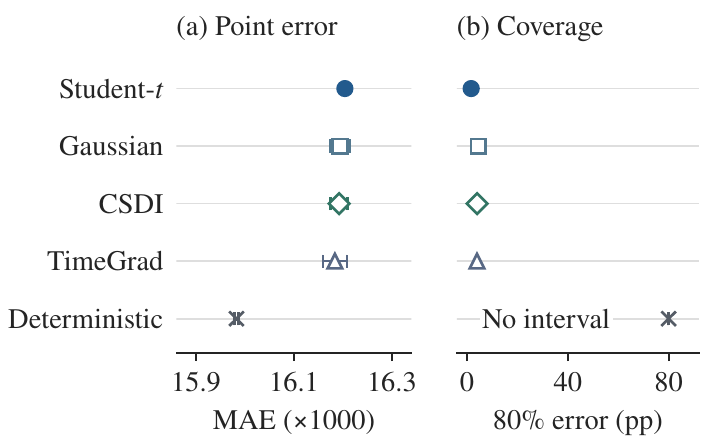}
\caption{Point error and absolute 80\% coverage error on 160 equities (three-seed mean $\pm$ SD). MAE varies by 1.4\% across all five models and by 0.13\% among diffusions. Coverage error ranges from 1.7 to 80.0 percentage points.}
\label{fig:accneutral}
\end{figure}

\subsection{Point Accuracy Versus Distributional Quality}
\label{sec:dissociation}

Table~\ref{tab:dist} and Figure~\ref{fig:accneutral} isolate the generative component. Point error cannot distinguish these models: MAE varies by only 1.4\% across all five models and by 0.13\% among the four diffusions, within cross-seed spread (See Figure~\ref{fig:accneutral}(a)). By contrast, distance from nominal 80\% coverage spans $47\times$ across the five models (1.7\,pp to 80.0\,pp) and 1.7\,pp to 4.5\,pp among the four diffusions (Figure~\ref{fig:accneutral}(b)). The deterministic Transformer attains the lowest MAE yet yields zero interval coverage and the worst error on every stylized fact in Table~\ref{tab:stylized}, with volatility-clustering, leverage, and return-autocorrelation distances roughly an order of magnitude above any diffusion (0.331, 0.229, and 0.197 vs.\ $\le 0.04$). Removing the stochastic generator thus lowers point error while eliminating distributional fidelity.

Replacing the point head with a per-step Student-$t$ likelihood head sharpens this ablation. The likelihood model attains empirical 80\% coverage of 0.67, compared with 0.78 for joint diffusion sampling, and has worse energy and variogram scores. A heavy-tailed marginal at each step thus leaves a detectable gap in the joint paths.

\begin{table}[t]
\centering
{\setlength{\tabcolsep}{2pt}%
\begin{tabular}{lccc}
\toprule
\textbf{Model} & \textbf{CRPS} $\downarrow$ & \textbf{Cov.\ 50 / 80 / 90} & \textbf{Kurt.\ gap} \\
\midrule
MD (Gaussian)             & 0.0120 & 0.469 / 0.755 / 0.852 & 11.04 \\
MD (Student-$t$) & 0.0120 & \textbf{0.507} / \textbf{0.783} / \textbf{0.871} & \textbf{4.24} \\
CSDI                      & 0.0119 & 0.470 / 0.760 / 0.857 & 10.97 \\
TimeGrad                  & 0.0120 & 0.476 / 0.760 / 0.857 & 11.35 \\
Deterministic             & --     & 0 / 0 / 0             & 13.27 \\
GARCH-$t$                 & \textbf{0.0113} & 0.479 / 0.769 / \textbf{0.871} & 84.7 \\
\bottomrule
\end{tabular}%
}
\caption{Distributional quality on 160 equities ($N{=}50$). Neural results are three-seed means. Bold marks the lowest CRPS and kurtosis gap or coverage closest to nominal.}
\label{tab:dist}
\end{table}

\begin{table}[t]
\centering
{\setlength{\tabcolsep}{2pt}%
\begin{tabular}{lcccc}
\toprule
\textbf{Model} & \textbf{Kurt.} & \textbf{Vol.\ clust.} & \textbf{Leverage} & \textbf{Ret.\ ACF} \\
\midrule
MD (Gaussian)             & 11.04 & 0.022 & 0.021 & 0.0056 \\
MD (Student-$t$) & \textbf{4.24} & 0.037 & \textbf{0.018} & \textbf{0.0016} \\
CSDI                      & 10.97 & 0.027 & 0.020 & 0.0049 \\
TimeGrad                  & 11.35 & \textbf{0.021} & 0.035 & 0.0035 \\
Deterministic             & 13.27 & 0.331 & 0.229 & 0.197 \\
\bottomrule
\end{tabular}%
}
\caption{Absolute stylized-fact gaps on 160 equities, averaged over three seeds. Bold marks the smallest gap.}
\label{tab:stylized}
\end{table}

\subsection{Tail Origins and Stability at Scale}
\label{sec:scale}

\begin{figure}[t]
\centering
\includegraphics[width=\columnwidth]{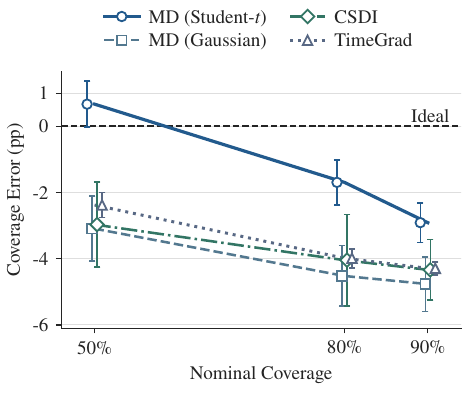}
\caption{Empirical minus nominal coverage on 160 equities (three-seed mean $\pm$ SD). Zero denotes exact calibration. Markers and error bars are offset horizontally at each nominal level.}
\label{fig:calib}
\end{figure}

\paragraph{Forward Noise Versus Capacity and Backbone.}
Within the diffusion family, tail shape tracks forward noise rather than model size or backbone. Scaling MD~(Gaussian) from 1.5M to 11.6M parameters keeps three-seed kurtosis distance flat (10.94 to 11.11), and CSDI (10.97) and TimeGrad (11.35) sit near the same level (Table~\ref{tab:dist}), while volatility clustering stays low throughout (0.02--0.04; Table~\ref{tab:stylized}). Substituting Student-$t$ ($\nu{=}5$) cuts kurtosis distance by about 60\%, from $11.04 \pm 0.43$ to $4.24 \pm 1.9$, at matched CRPS and improved calibration, as illustrated in Figure~\ref{fig:calib}.

\paragraph{Degrees-of-Freedom Sensitivity.}
In a post hoc sweep, empirical 80\% coverage rose from 0.767 for the Gaussian model to 0.786 at $\nu=5$, with similar CRPS. At $\nu=3$, the kurtosis distance was of order $10^4$. The sensitivity of this moment to the tail index helps explain why coverage and moment matching should be reported separately.

\paragraph{Reverse-Chain Localization.}
Substituting Student-$t$ noise into only a subset of the $T{=}100$ reverse steps of a trained MD~(Student-$t$) checkpoint without retraining isolates where tails enter. Purely Gaussian reverse noise yields kurtosis distance 9.98, showing the denoiser does not independently generate heavy tails; Student-$t$ noise at all steps recovers 4.79. Applying Student-$t$ only during the first 25 high-noise steps reaches 2.32, whereas late low-noise steps remain near 10. Coverage stays within 0.78--0.80 throughout, indicating that calibration and tail shape are distinct axes driven by high-noise early steps absent from a per-step likelihood head.

\paragraph{Statistical Uncertainty.}
A date-clustered panel bootstrap over $1{,}760$ non-overlapping windows confirms both gains relative to MD~(Gaussian): kurtosis gap $+4.9$ (95\% CI $[4.0, 6.0]$) and 80\% coverage gain $+0.018$ ($[0.015, 0.022]$) at negligible CRPS difference. Because coverage alone cannot distinguish heavier tails from wider intervals, we read Figure~\ref{fig:calib} jointly with CRPS and tail diagnostics.

\paragraph{Scale Robustness and Modern Baselines.}
Curated-panel kurtosis separation does not survive at market scale. Across all 3,015 equities, pooled excess kurtosis is dominated by micro-cap outliers, saturating near $\approx 1.8 \times 10^{5}$ for every model. Interval calibration remains informative: MD~(Student-$t$) preserves the smallest 80\% coverage gap on both panels (0.747 vs.\ 0.722 at full scale, $+0.025$ over Gaussian; Table~\ref{tab:fulluniv}). Against post-2023 diffusion baselines (Table~\ref{tab:sota}), MD~(Student-$t$) achieves the best 80\% coverage error (0.0100), energy (0.1057), and variogram ($0.916\times 10^{-3}$) within 0.1\% relative CRPS of the best model. Pooled kurtosis is again outlier-driven across seeds 7/17/27 (Student-$t$: 49/57/191; Gaussian: 62/60/61), while Student-$t$ lowers ES understatement bias ($+0.047$ vs.\ $+0.061$). No model dominates every column, placing MD~(Student-$t$) on the Pareto frontier and showing that large-scale tail evaluation should rely on calibration and VaR/ES rather than moment matching.

\begin{table}[t]
\centering
{\setlength{\tabcolsep}{3pt}%
\begin{tabular}{lccc}
\toprule
\textbf{Model} & \textbf{CRPS} $\downarrow$ & \textbf{Full 80\%} & \textbf{Curated 80\%} \\
\midrule
MD (Student-$t$) & 0.0163 & \textbf{0.747} & \textbf{0.783} \\
MD (Gaussian)             & 0.0163 & 0.722 & 0.755 \\
CSDI                      & 0.0163 & 0.726 & 0.760 \\
TimeGrad                  & \textbf{0.0162} & 0.734 & 0.760 \\
\bottomrule
\end{tabular}%
}
\caption{Full-universe and curated-panel results from the same checkpoints ($N{=}50$, three seeds). Bold marks the lowest CRPS or coverage closest to 0.80.}
\label{tab:fulluniv}
\end{table}

\begin{table*}[t]
\centering
{\setlength{\tabcolsep}{5pt}%
\begin{tabular}{lcccc}
\toprule
\textbf{Metric} & \textbf{MD (Gaussian)} & \textbf{MD (Student-$t$)} & \textbf{NsDiff-style} & \textbf{TSDiff-style} \\
\midrule
CRPS ($\times 10^{2}$) & \textbf{1.4305$\pm$0.0031} & 1.4316$\pm$0.0004 & 1.4386$\pm$0.0060 & 1.4314$\pm$0.0021 \\
80\% coverage error & 0.0161$\pm$0.0120 & \textbf{0.0100$\pm$0.0057} & 0.0205$\pm$0.0045 & 0.0138$\pm$0.0107 \\
90\% coverage error & 0.0246$\pm$0.0100 & 0.0226$\pm$0.0067 & \textbf{0.0119$\pm$0.0141} & 0.0174$\pm$0.0090 \\
Kurtosis gap & 61.14$\pm$0.74 & 99.09$\pm$79.64 & 222.09$\pm$156.52 & \textbf{60.58$\pm$0.22} \\
Energy score & 0.1058$\pm$0.0003 & \textbf{0.1057$\pm$0.0001} & 0.1060$\pm$0.0001 & 0.1061$\pm$0.0001 \\
Variogram ($\times 10^{3}$) & 0.918$\pm$0.003 & \textbf{0.916$\pm$0.005} & 0.949$\pm$0.014 & 0.927$\pm$0.002 \\
1\% VaR breach rate & 0.0326$\pm$0.0123 & 0.0365$\pm$0.0058 & 0.0340$\pm$0.0202 & \textbf{0.0312$\pm$0.0028} \\
\bottomrule
\end{tabular}%
}
\caption{Matched baselines on 160 equities (40 epochs, 960 test windows, $N{=}50$). Entries are three-seed means $\pm$ SD. Bold marks the smallest mean. Coverage errors are absolute. The 1\% VaR breach rate is exploratory at this sample size.}
\label{tab:sota}
\end{table*}

\subsection{Classical Econometric Baseline}
\label{sec:garch}

The per-origin GARCH(1,1)-$t$ fits have a mean $\nu$ of 4.94 across the 960 evaluated asset--origin pairs. GARCH-$t$ attains the lowest CRPS (0.0113; Table~\ref{tab:dist}) on the 160-stock panel. On a separate matched check (960 windows, $N{=}200$), the 1\% VaR breach rates are 0.018 for MD~(Student-$t$) and 0.019 for GARCH-$t$, with empirical 80\% coverage of 0.786 and 0.779, respectively. GARCH-$t$ has a large pooled kurtosis gap (84.7) despite its competitive coverage, illustrating how these diagnostics can rank the same model differently. The fitted GARCH parameters are asset-specific, while the single MD~(Student-$t$) checkpoint can be applied directly to an unseen series.

\subsection{Zero-Shot Transfer to Unseen Crises and Assets}
\label{sec:transfer}

\begin{figure}[t]
\centering
\includegraphics[width=\columnwidth]{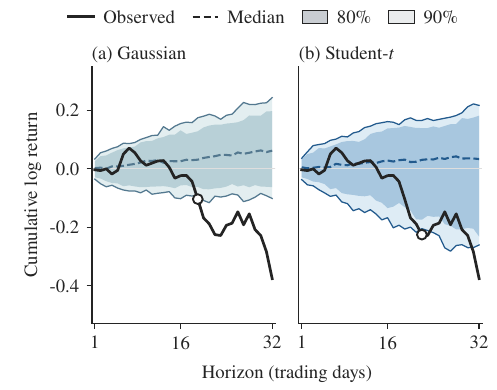}
\caption{BDC during the 2020 crash. From the same history, each model generates 150 paths. Circles mark the first exit from the pointwise 90\% band. The realized path stays inside for 18 of 32 days under Gaussian noise and 28 under Student-$t$ noise.}
\label{fig:fan}
\end{figure}

Across three held-out equity crises in Table~\ref{tab:crisis}, MD~(Student-$t$) achieves the closest 80\% coverage in every episode (0.689, 0.603, and 0.764). On $q_{05}$ crash hit-rate, it outperforms MD~(Gaussian) and CSDI across all three crises, leads on 2022 (0.908), lies within seed std ($\le 0.03$) of TimeGrad on 2008 (0.852 vs.\ 0.864), and trails TimeGrad on 2020 (0.640 vs.\ 0.658), where TimeGrad achieves higher crash coverage without improving 80\% calibration (0.600 vs.\ 0.603) or kurtosis fidelity (11.35 vs.\ 4.24). Drawdown hit-rates mirror this pattern, whereas rebound hit-rates differ by under 0.01 across models; all models still under-cover during crashes, so gains are downside-focused. In a representative COVID-2020 window (Figure~\ref{fig:fan}), the crash leaves the Gaussian 90\% band on day 19 (18/32 steps inside), while the Student-$t$ band contains 28/32 steps, with exits on days 22--23 and 31--32.

The same equity-trained checkpoints replicate this ordering zero-shot on unseen assets. On index and sector ETFs (Table~\ref{tab:xasset}), MD~(Student-$t$) stays closest to 80\% coverage across all three crises (0.751, 0.653, and 0.755) and leads crash hit-rate on 2022 (0.915). Under the stronger shift to cryptocurrencies (BTC and ETH), the margin narrows but holds: MD~(Student-$t$) is closest to 80\% coverage on 2020 and statistically tied with TimeGrad on 2022. Because only forward noise separates MD~(Student-$t$) from MD~(Gaussian), transfer reflects the generative process rather than training-set memorization.

\begin{table}[t]
\centering
{\setlength{\tabcolsep}{2pt}%
\begin{tabular}{lcccccc}
\toprule
 & \multicolumn{2}{c}{\textbf{2008}} & \multicolumn{2}{c}{\textbf{2020}} & \multicolumn{2}{c}{\textbf{2022}} \\
\cmidrule(lr){2-3}\cmidrule(lr){4-5}\cmidrule(lr){6-7}
\textbf{Model} & \textbf{Crash} & \textbf{Cov.} & \textbf{Crash} & \textbf{Cov.} & \textbf{Crash} & \textbf{Cov.} \\
\midrule
MD (Gaussian)           & 0.795 & 0.668 & 0.616 & 0.593 & 0.839 & 0.733 \\
MD (Stud.-$t$) & 0.852 & \textbf{0.689} & 0.640 & \textbf{0.603} & \textbf{0.908} & \textbf{0.764} \\
CSDI                    & 0.804 & 0.667 & 0.614 & 0.590 & 0.863 & 0.740 \\
TimeGrad                & \textbf{0.864} & 0.674 & \textbf{0.658} & 0.600 & 0.905 & 0.735 \\
\bottomrule
\end{tabular}%
}
\caption{Crisis recovery on US equities ($N{=}48$, three-seed means, SD $\leq 0.03$). Bold marks the highest $q_{05}$ crash-depth hit rate or coverage closest to 0.80.}
\label{tab:crisis}
\end{table}

\begin{table}[t]
\centering
{\setlength{\tabcolsep}{2pt}%
\begin{tabular}{lcccccc}
\toprule
 & \multicolumn{2}{c}{\textbf{2008}} & \multicolumn{2}{c}{\textbf{2020}} & \multicolumn{2}{c}{\textbf{2022}} \\
\cmidrule(lr){2-3}\cmidrule(lr){4-5}\cmidrule(lr){6-7}
\textbf{Model} & \textbf{Crash} & \textbf{Cov.} & \textbf{Crash} & \textbf{Cov.} & \textbf{Crash} & \textbf{Cov.} \\
\midrule
MD (Gaussian)           & 0.803 & 0.723 & 0.648 & 0.637 & 0.833 & 0.724 \\
MD (Stud.-$t$) & 0.868 & \textbf{0.751} & 0.658 & \textbf{0.653} & \textbf{0.915} & \textbf{0.755} \\
CSDI                    & 0.837 & 0.731 & 0.650 & 0.650 & 0.895 & 0.741 \\
TimeGrad                & \textbf{0.880} & 0.724 & \textbf{0.668} & 0.644 & 0.898 & 0.726 \\
\bottomrule
\end{tabular}%
}
\caption{Zero-shot transfer to index and sector ETFs using the equity checkpoints and scalers. Bold marks the highest three-seed mean crash-depth hit rate or coverage closest to 0.80.}
\label{tab:xasset}
\end{table}

\subsection{Survivorship Stress Test}
\label{sec:survivorship}

\begin{figure}[t]
\centering
\includegraphics[width=\columnwidth]{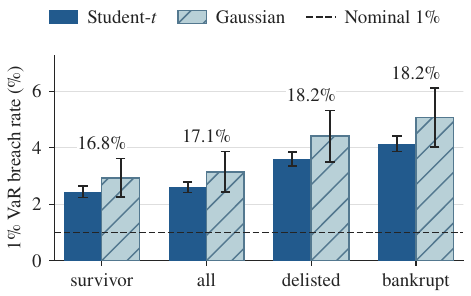}
\caption{CRSP 32-day 1\% VaR breaches. Bars show three-seed means with one sample SD ($N=200$ paths per window). Labels show the relative decrease from Gaussian to Student-$t$. The dashed line marks the nominal 1\% rate. Bankruptcy-labeled stocks are a subset of delisted stocks.}
\label{fig:surv}
\end{figure}

In the 25,306-stock source universe, realized daily 1\% ES is $-15.84\%$ across all stocks and $-13.40\%$ among survivors. The forecasting experiment uses 2,916 test windows per seed from the 2,007-stock modeling panel. For each window, we compound the 32 daily simple returns and count a breach when the realized terminal return falls below the simulated 1st percentile. Simulated wealth is absorbed at zero if a daily return is at or below $-1$. Across three seeds, 26 Student-$t$ paths contained a daily return below $-1$. Using the unbounded algebraic product gives the same 1\% breach counts in all four groups. Gaussian and Student-$t$ mean breach rates, respectively, are 2.93\% and 2.44\% for survivors, 3.14\% and 2.61\% overall, 4.41\% and 3.61\% for delisted stocks, and 5.06\% and 4.14\% for the bankruptcy-labeled subset (Figure~\ref{fig:surv}). This subset contains 362 windows from 19 stocks. Its three seed-level differences are $-1.66$, $-1.10$, and 0.00 percentage points (Student-$t$ minus Gaussian).

The groups in Figure~\ref{fig:surv} overlap. The 416 delisted-stock windows include all 362 bankruptcy-labeled windows. The other 54 come from three stocks and contain zero 1\% breaches under either model. This accounts for the identical relative reduction in the delisted and bankruptcy-labeled groups, despite their different absolute breach rates. The overall rate also includes 2,500 survivor windows per seed.

To assess dependence, we resampled paired windows in whole-stock clusters and, separately, in 28-day calendar blocks (2,000 resamples per seed). In the bankruptcy-labeled group, the 95\% stock-cluster intervals for the difference included zero in every seed. The date-block intervals lay below zero in the first two seeds and included zero in the third. Several windows can come from the same firm during the same decline. The 19 stocks and their repeated forecast origins therefore determine how precisely this cohort comparison can be interpreted.

\section{Discussion}
\label{sec:discussion}

\paragraph{Learned Dynamics Versus Forward-Process Bias.}
Our results separate what diffusion learns from what the forward process injects. Conditional risk timing, namely when intervals widen or skew, is captured across backbones and disappears only when the generator is removed, explaining consistent volatility clustering and leverage recovery. Under matched budgets, tail shape is controlled mainly by the forward noise: unit-variance Student-$t$ acts as a Gaussian scale mixture that allows crash-sized moves within the same variance budget. This does not imply a Gaussian-forward model cannot learn heavy tails, but shows forward noise is the practical lever for improving tails and calibration jointly at CRPS parity across unseen regimes.

\paragraph{Implications for Evaluation.}
Across its four panels, \benchmark{} distinguishes three aspects conflated by single-metric leaderboards: point error versus distributional fidelity (where MAE ranking inverts risk utility), scale-robust calibration versus outlier-dominated fourth moments, and surviving versus delisted extremes. Note that ANON is accuracy-neutral rather than accuracy-free: point error (MAE) is reported alongside coverage in Figure~\ref{fig:accneutral} as a companion diagnostic rather than an isolated objective. Overall, the heavy-tailed instrument yields a reproducible central-interval calibration gain, while deep-tail 1\% VaR stays over-breached across all models, leaving extreme-quantile calibration open.

\paragraph{Scope and Limitations.}
Our claims remain bounded by the evidence. Crisis improvements are moderate, relative, and downside-focused: rebound is comparable across models, every method under-covers in crashes, and 1\% VaR is Monte Carlo limited (0.5 expected tail samples at $N{=}50$; two at $N{=}200$). The modern-baseline comparison reflects a Pareto trade-off, not uniform dominance. Primary crisis and transfer panels use currently listed US equities, complemented by the separate CRSP fit including delisted stocks. The Student-$t$ forward reuses Gaussian DDPM reverse coefficients as one controlled diagnostic, not an exact heavy-tailed posterior or optimal generator. Finally, we claim no trading alpha: transaction costs, market impact, and portfolio constraints lie outside conditional distribution reconstruction.

\section{Conclusion}
\label{sec:conclusion}

\benchmark{} compares point forecasts and conditional return paths on shared windows. The lowest-MAE model yields zero interval coverage. Student-$t$ noise brings 80\% coverage closer to nominal on both 160 and 3,015 equities, even as outliers dominate pooled kurtosis. The ordering also appears on unseen ETFs. On CRSP, switching from Gaussian to Student-$t$ lowers 32-day 1\% VaR breaches from 5.06\% to 4.14\% in the bankruptcy-labeled group and from 2.93\% to 2.44\% among survivors. Both variants breach more often than the nominal 1\% rate. We release the code, manifest builders, synthetic examples, and evaluation protocol.

\section*{Acknowledgments}
The first author would like to thank his parents for their constant love and unwavering support. Their encouragement has been a steady source of strength throughout this research.

\bibliography{aaai2027}


\clearpage
\appendix
\setcounter{table}{0}
\renewcommand{\thetable}{S\arabic{table}}
\twocolumn[{\centering\Large\bfseries Supplementary Material\par\vspace{1.2em}}]
\fontsize{9.5}{10.35}\selectfont
\setlength{\textfloatsep}{7pt plus 2pt minus 2pt}
\setlength{\floatsep}{7pt plus 2pt minus 2pt}
\setlength{\intextsep}{6pt plus 2pt minus 2pt}
\setlength{\abovecaptionskip}{4pt}
\setlength{\belowcaptionskip}{3pt}

\section{Window Construction and Training}
\label{app:windows}

\paragraph{Information at Forecast Origin.}
For each asset, the model observes 128 feature rows and generates 32 daily returns. The context includes the last observed close. Trailing features, including 20-return volatility, can depend on bars before the context starts. Standard evaluation windows stay within their calendar split. The crisis panel admits windows whose targets overlap the episode and scores the complete target path. This protocol lets the forecast use any shock already visible at the origin. The 2008 episode is an interior holdout, as described in ``Benchmark Construction''.

\paragraph{Crisis Exclusion Boundary.}
The original pipeline constructs trailing features before excluding crisis dates. Immediately after the June 2009 boundary, the first retained return uses the last excluded close, and the rolling volatility carries that dependency into subsequent rows. In the 160-stock training panel, 3,200 of 613,760 scaler-eligible rows and 640 of 102,400 training contexts depended on an excluded bar. None of the training targets had this direct dependency. A stricter rerun removed those contexts, omitted the affected scaler rows, and refitted both diffusion variants. The fixed validation and test windows were retained. ``Crisis Path Diagnostics'' reports the resulting crisis comparison.

\paragraph{Reference Models.}
The reference encoder and denoiser use width 192, four layers each, and six attention heads. The denoiser cross-attends to the encoded history. The reference capacity runs minimize noise-prediction MSE with AdamW, learning rate $2\times10^{-4}$, weight decay $10^{-4}$, dropout 0.1, and gradient clipping at 1.0. The main comparisons match the architecture, features, and evaluation budget within each panel. The matched modern-baseline comparison in Table~\ref{tab:sota} uses a separate 40-epoch training budget.

\section{Point and Path Scores}
\label{app:head}

The point baseline in ``Point Accuracy Versus Distributional Quality'' supplies a single path. To check whether the difference in scores extends to two stochastic forecasts, we attach a factorized Student-$t$ likelihood head to the same encoder. The head predicts a distribution for each horizon and is fitted by negative log likelihood with degrees of freedom greater than four. Given the encoded history, its horizon draws are independent. We score its paths against the same outcomes as the Student-$t$ diffusion.

\begin{table}[!htbp]
\centering
\small\setlength{\tabcolsep}{2.5pt}
\caption{Factorized likelihood head and joint diffusion on the equity test panel (seed 7). The kurtosis column is the absolute gap from the realized excess kurtosis.}
\label{tab:supp-head}
\begin{tabular}{lrrrrr}
\toprule
Model & CRPS & Cov. 80 & Kurt. & Energy & Variog. \\
\midrule
Student-$t$ head & .0131 & .669 & 2.48 & .097 & .560 \\
Student-$t$ MD   & .0120 & .785 & 6.38 & .089 & .520 \\
\bottomrule
\end{tabular}
\end{table}

The factorized head has a smaller pooled kurtosis gap (2.48 versus 6.38). Its coverage is 0.669 at a nominal 0.80, compared with 0.785 for diffusion. Diffusion also has lower CRPS, energy, and variogram scores in this comparison. A pooled marginal moment therefore favors a different model from the scores computed on the forecast paths. The comparison is based on one training seed.

\section{Innovation Law and Sampler Sensitivity}
\label{app:noise}

\paragraph{What Scale Mixture Fixes.}
Let $z\sim\mathcal{N}(0,1)$ and $u\sim\chi^2_\nu$ be independent. A standardized Student-$t$ innovation is
\begin{equation}
\epsilon=z\sqrt{(\nu-2)/u},\qquad \nu>2.
\end{equation}
Conditional on $u$, the innovation is Gaussian with variance $(\nu-2)/u$. The unconditional variance is one. For $\nu>4$ the excess kurtosis of the innovation is $6/(\nu-4)$. The fourth moment is infinite at $\nu=3$. These facts concern the noise law in Eq.~\eqref{eq:forward}. The denoiser is nonlinear, so the distribution of its generated returns and the width of its forecast intervals are empirical quantities. The sampler retains the Gaussian DDPM reverse coefficients, as in ``Evaluation Protocol and Instrument''.

\paragraph{Step Count and Tail Index.}
Tables~\ref{tab:supp-steps} and~\ref{tab:supp-df} vary the number of diffusion steps and the tail index in separate seed-7 probes. At 50 and 100 steps, 80\% coverage is 0.786 and CRPS is 0.0120, while the kurtosis gap falls from 24.62 to 7.03. In the tail-index sweep, coverage gets closest to 0.80 at $\nu=3$, where the kurtosis gap rises to approximately $1.8\times 10^4$. The $\nu=5$ setting gives a much smaller moment gap with similar CRPS. The probes measure how the diagnostics respond to the configuration on this panel.

\begin{table}[!htbp]
\centering
\small\setlength{\tabcolsep}{4pt}
\caption{Diffusion-step sensitivity for Student-$t$ MD ($\nu=5$, seed 7, 960 test windows, 50 paths per window).}
\label{tab:supp-steps}
\begin{tabular}{rrrrr}
\toprule
Steps & Cov. 80 & Cov. 90 & CRPS & Kurt. gap \\
\midrule
50  & .786 & .874 & .0120 & 24.62 \\
100 & .786 & .871 & .0120 & 7.03 \\
200 & .806 & .887 & .0121 & 8.59 \\
\bottomrule
\end{tabular}
\end{table}

\begin{table}[!htbp]
\centering
\small\setlength{\tabcolsep}{4pt}
\caption{Noise-law sensitivity on the curated equity panel (seed 7, model width 192).}
\label{tab:supp-df}
\begin{tabular}{lrrr}
\toprule
Noise law & Cov. 80 & CRPS & Kurt. gap \\
\midrule
Gaussian & .767 & .0120 & 11.6 \\
Student-$t$, $\nu=7$ & .784 & .0120 & 7.77 \\
Student-$t$, $\nu=5$ & .786 & .0120 & 5.19 \\
Student-$t$, $\nu=3$ & .801 & .0121 & $1.8\times10^4$ \\
\bottomrule
\end{tabular}
\end{table}

\paragraph{Initial Draw and Reverse-Step Innovations.}
The early-versus-late sweep in ``Tail Origins and Stability at Scale'' pairs an early Student-$t$ intervention with a Student-$t$ initial draw and a late intervention with a Gaussian initial draw. It measures a difference between two sampling configurations. To separate the two changes, we cross the initial law with the placement of Student-$t$ reverse innovations and keep the trained denoiser fixed. The follow-up uses three Student-$t$ checkpoints, 240 shared windows from 40 equities, and 200 paths per window. All other reverse innovations are Gaussian.

\begin{table}[!htbp]
\centering
\small\setlength{\tabcolsep}{3pt}
\caption{Pooled excess kurtosis of generated daily returns under the crossed sampling interventions. Entries average the three checkpoint-level statistics. The realized value on these windows is 11.35.}
\label{tab:supp-factorial}
\begin{tabular}{lrrrr}
\toprule
Initial law & None & First 25 & Last 25 & All \\
\midrule
Gaussian    & 1.4909 & 1.5456 & 1.4928 & 1.5512 \\
Student-$t$ & 8.1839 & 8.8877 & 8.8762 & 8.0280 \\
\bottomrule
\end{tabular}
\end{table}

With Gaussian reverse innovations, changing the initial law raises pooled excess kurtosis from 1.49 to 8.18. At a fixed Gaussian initial law, moving the 25 Student-$t$ innovations from late to early raises kurtosis by 0.053. At a fixed Student-$t$ initial law, the difference is 0.011, and both the asset-cluster and calendar-block intervals include zero. The initial draw accounts for the larger change on this subset. The comparison measures sampling sensitivity at fixed checkpoints.

\section{Crisis Path Diagnostics}
\label{app:crisis-details}

The crash-depth score in the main text uses the minimum of the cumulative return path. Here we also score maximum peak-to-trough drawdown and rebound from the trough. A hit occurs when the realized drawdown or rebound lies below the respective 95th percentile of the simulated values. The hit rate has a nominal level of 0.95 under continuous calibration with population quantiles. These scores inspect distinct aspects of the path. For instance, the 2020 BDC example in Figure~\ref{fig:fan} shows when the observed path leaves a pointwise band, while Table~\ref{tab:supp-recovery} compares entire-path statistics over the episode.

\begin{table}[!htbp]
\centering
\small\setlength{\tabcolsep}{2pt}
\caption{Drawdown (DD) and rebound (RB) hit rates on the three crisis-overlap panels. Each episode contributes 340 windows, with 48 paths per window. Entries average seeds 7, 17, and 27.}
\label{tab:supp-recovery}
\begin{tabular}{lrrrrrr}
\toprule
& \multicolumn{2}{c}{2008} & \multicolumn{2}{c}{2020} & \multicolumn{2}{c}{2022} \\
\cmidrule(lr){2-3}\cmidrule(lr){4-5}\cmidrule(lr){6-7}
Model & DD & RB & DD & RB & DD & RB \\
\midrule
MD (Gaussian)    & .794 & .890 & .575 & .687 & .846 & .922 \\
MD (Student-$t$) & .848 & .897 & .614 & .700 & .922 & .925 \\
CSDI             & .795 & .888 & .578 & .701 & .866 & .919 \\
TimeGrad         & .845 & .869 & .635 & .675 & .910 & .903 \\
\bottomrule
\end{tabular}
\end{table}

Student-$t$ MD improves the drawdown hit rate over Gaussian MD by 5.4, 3.9, and 7.6 percentage points in the three episodes. TimeGrad has the highest drawdown hit rate in 2020. The corresponding rebound differences between the two MD variants are 0.7, 1.3, and 0.3 percentage points. The separation is larger for downside path behavior than for the rebound.

\paragraph{Sensitivity to Exclusion Rules.}
Under the stricter construction in ``Window Construction and Training'', the two reference variants were retrained over three seeds. On the pooled panel of 1,020 crisis windows, Gaussian MD achieves 68.81\% coverage for nominal 80\% intervals, and Student-$t$ MD achieves 70.57\%. The comparison uses the same crisis windows and a distinct training protocol. It supports the coverage ordering under exclusion of the affected feature rows and contexts.

\section{Tail Risk and Listing Status}
\label{app:tail}

\paragraph{Synthetic Stress.}
We replace 5\% of the realized equity paths with monotone bankruptcy-like losses and score the same forecasts against these outcomes. In the seed-7 check, 90\% coverage falls from .798 to .763 for Gaussian MD and from .864 to .821 for Student-$t$ MD. The 1\% terminal breach rate rises from .073 to .121 and from .025 to .074, respectively. CRPS rises from .0120 for both models to .0162 for Gaussian MD and .0163 for Student-$t$ MD. The corresponding pooled kurtosis gaps rise from 11.57 to 418.1 and from 7.03 to 413.6. The intervention changes only the realized paths used for scoring. It provides a controlled stress comparison before examining the historical CRSP panel.

\paragraph{Daily Losses and Terminal Forecasts.}
The full CRSP source universe supports the daily tail estimates in Table~\ref{tab:supp-realized}. For terminal forecasting we use the separate 2,007-stock modeling panel from ``Survivorship Stress Test''. Its bankruptcy label records the eventual listing outcome. The evaluated bankruptcy subset has 362 windows from 19 stocks per seed. It contains no realized day with a return of exactly $-1$.

\begin{table}[!htbp]
\centering
\small\setlength{\tabcolsep}{3pt}
\caption{Realized daily downside risk in the 25,306-stock CRSP universe, 2000--2025. VaR and ES are signed returns. Tail frequencies use the scale in each column heading.}
\label{tab:supp-realized}
\begin{tabular}{lrrrr}
\toprule
& 1\% VaR & 1\% ES & $P(r<-.5)$ & $P(r<-.9)$ \\
Group & (\%) & (\%) & ($10^{-5}$) & ($10^{-6}$) \\
\midrule
Survivors & $-8.9$ & $-13.4$ & 4.8 & 1.3 \\
All stocks & $-10.4$ & $-15.8$ & 8.6 & 2.9 \\
Delisted & $-11.9$ & $-18.0$ & 13.1 & 4.9 \\
Bankruptcy & $-16.6$ & $-24.8$ & 37.0 & 15.3 \\
\bottomrule
\end{tabular}
\end{table}

\paragraph{Compounding and Forecast Support.}
For daily simple returns $u_h$, terminal return is $\prod_{h=1}^{32}(1+u_h)-1$. In the projected forecasts, simulated wealth stays at zero once a path reaches a return at or below $-1$. Across seeds the Student-$t$ samples contain 6, 7, and 13 simulated daily values below $-1$, respectively. None occur in the bankruptcy subset. The raw product and the zero-wealth projection yield identical 1\% breach counts in the four groups displayed in Figure~\ref{fig:surv}. Table~\ref{tab:supp-crsp} reports the projected results. Most scored horizons consist of 32 daily returns. Two retained survivor targets across the stored seed arrays include a source record flagged as covering multiple periods.

\begin{table}[!htbp]
\centering
\small\setlength{\tabcolsep}{3pt}
\caption{Terminal CRSP breach rates (percent) after compounding daily simple returns with zero wealth absorbing. Entries show mean $\pm$ sample SD across three model seeds. Each test window has 200 simulated paths.}
\label{tab:supp-crsp}
\begin{tabular}{lrrr}
\toprule
Group & Windows & Gaussian & Student-$t$ \\
\midrule
\multicolumn{4}{l}{\textit{Nominal 1\% tail}} \\
Survivors & 2,500 & $2.93\pm0.69$ & $2.44\pm0.20$ \\
All windows & 2,916 & $3.14\pm0.72$ & $2.61\pm0.19$ \\
Delisted & 416 & $4.41\pm0.91$ & $3.61\pm0.24$ \\
Bankruptcy & 362 & $5.06\pm1.05$ & $4.14\pm0.28$ \\
\addlinespace
\multicolumn{4}{l}{\textit{Nominal 5\% tail}} \\
Survivors & 2,500 & $6.85\pm1.77$ & $6.59\pm0.54$ \\
All windows & 2,916 & $6.86\pm1.69$ & $6.61\pm0.51$ \\
Delisted & 416 & $6.89\pm1.23$ & $6.73\pm0.42$ \\
Bankruptcy & 362 & $7.64\pm1.42$ & $7.46\pm0.48$ \\
\bottomrule
\end{tabular}
\end{table}

\enlargethispage{2\baselineskip}
\paragraph{Interpreting Breach Rates.}
The corrected modern-baseline forecasts in Table~\ref{tab:sota} have 1\% breach rates from 3.12\% to 3.65\%. The corresponding nominal tail has only 0.5 expected samples per window at $N=50$, compared with two in the CRSP study at $N=200$. Unconditional coverage tests compare observed and target breach frequencies \citep{kupiec1995techniques}. The independence component of conditional coverage \citep{christoffersen1998interval} is sensitive to ordering in a pooled panel, where observations share assets and dates. This is why the main CRSP comparison reports separate stock-cluster and 28-day block resamples of paired forecast windows. In the bankruptcy subset, asset-cluster intervals include zero in all three seeds, while date-block intervals exclude zero in the first two. The result describes a difference in mean breach rates on this cohort, with precision limited by repeated observations from the same firms.

\end{document}